\pdfoutput=1
\documentclass[10pt,twocolumn,letterpaper]{article}

\PassOptionsToPackage{table}{xcolor}
\usepackage[pagenumbers]{cvpr}
\usepackage[hyphens]{url}
\usepackage{graphicx}
\usepackage{caption}
\usepackage{amsmath,amssymb}
\usepackage{booktabs}
\usepackage{multirow}
\usepackage{makecell}
\usepackage{array}
\usepackage{adjustbox}
\usepackage{microtype}
\usepackage{placeins}
\usepackage{float}
\usepackage{needspace}
\definecolor{cvprblue}{rgb}{0.21,0.49,0.74}
\usepackage[
  pagebackref,
  breaklinks,
  colorlinks,
  allcolors=cvprblue,
  pdftitle={OneReal: Real-Anchored Supervision for Generalizable AI-Generated Image Detection},
  pdfauthor={Haoen Feng, Kailing Zeng, Yixuan Guo, Sihao Yang, Siyuan Yin, JunXi Li, Yiming Lin, Bin Zhou, Renzhang Chen, Quanlong Guan}
]{hyperref}

\title{OneReal: Real-Anchored Supervision for Generalizable AI-Generated Image Detection}
\author{
Haoen Feng \quad Kailing Zeng \quad Yixuan Guo \quad Sihao Yang \quad Siyuan Yin \\
JunXi Li \quad Yiming Lin \quad Bin Zhou \quad Renzhang Chen\thanks{Corresponding author: \texttt{jnulion@jnu.edu.cn}.} \quad Quanlong Guan \\
Jinan University
}

\begin{document}
\maketitle

\begin{abstract}
Detecting AI-generated images in the wild requires generalization across unseen
generators and diverse image-processing conditions.
However, real and fake training collections often differ in content, source,
and processing history, allowing detectors to exploit collection-specific cues
rather than transferable formation evidence.
We propose OneReal, a real-anchored supervision strategy that assigns
real-preserving roles to each original image and its blurred view, and
artifact-bearing roles to its SD2.1-VAE reconstruction and blurred
reconstruction, so both classes share source content and blur coverage while
the label change follows the reconstruction path.
Label-symmetric random rotations add orientation coverage to this quartet.
The resulting image--label pairs train rank-8 low-rank adaptation (LoRA)
adapters and a linear head on a frozen DINOv3-H+/16 backbone using standard
cross-entropy, with single-image inference.
Using 7,000 real-image anchors, OneReal achieves 96.32\% accuracy and 98.48\%
average precision across six benchmark families, and 94.79\% and 97.50\%,
respectively, on four challenging open-scene and social-media benchmarks,
demonstrating transfer from a compact real-anchored training set.
\end{abstract}

\section{Introduction}

AI-generated images often reach detectors after reposting, resizing,
compression, blur, or screen capture has altered their low-level features.
Reliable detection therefore requires features that transfer beyond the
generators and processing conditions represented in training. Cross-generator
and in-the-wild evaluations expose the gap between training-set discrimination
and transfer to public distribution channels
\cite{ojha2023towards,zhu2023genimage,yan2024sanity,cavia2024real}.

\begin{figure}[t]
\centering
\includegraphics[width=\columnwidth]{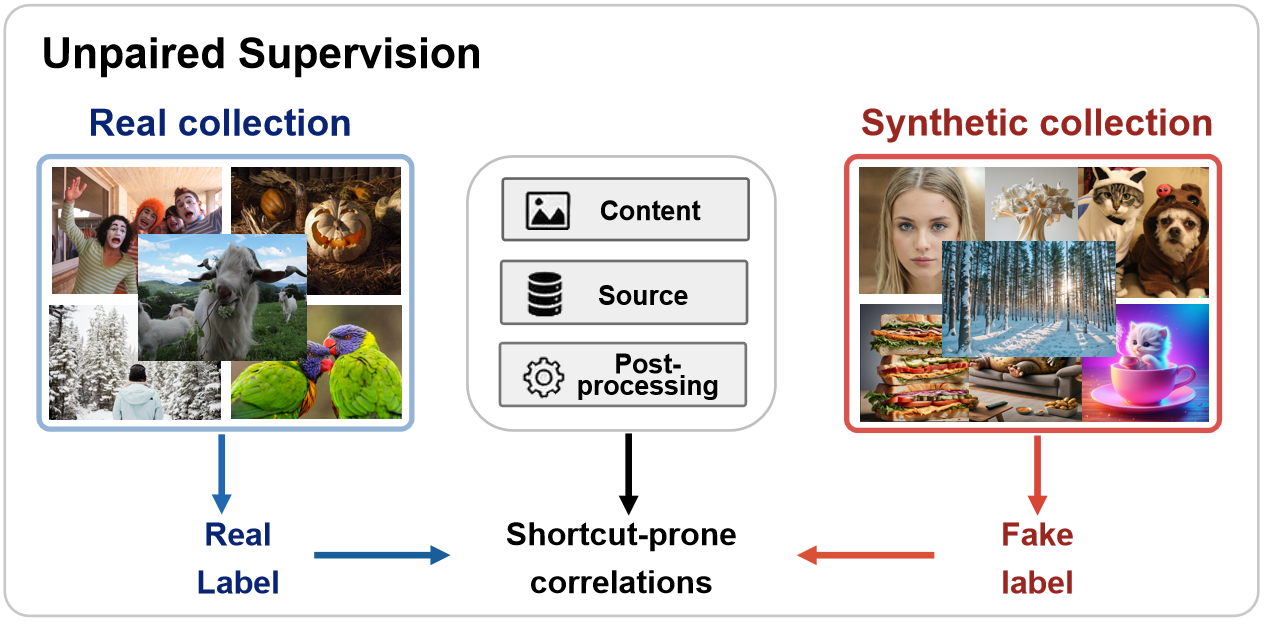}
\caption{Conventional unpaired supervision can entangle
authenticity with collection-specific content, source, and post-processing cues.}
\label{fig:unpaired_supervision}
\end{figure}

Real and synthetic training images often come from different collections,
allowing source signatures and class-specific processing to become shortcuts
\cite{geirhos2020shortcut}. Prior work addresses transfer through feature
learning, reconstruction, distribution alignment, and wider generator coverage
\cite{cozzolino2024raising,chen2024drct,rajan2024aligned,chen2025dual,park2025community}.
Figure~\ref{fig:unpaired_supervision} illustrates the supervision ambiguity:
in unpaired collections, the real/fake label can be confounded with web source,
compression recipe, or category distribution. Source matching controls some of
these differences, but leaves a view-design question: which observation changes
should be shared across labels? A transformation can broaden processing
coverage while attenuating formation evidence. Its usefulness therefore
depends on both its label assignment and the evidence it retains.

\begin{figure*}[t]
\centering
\includegraphics[width=\textwidth]{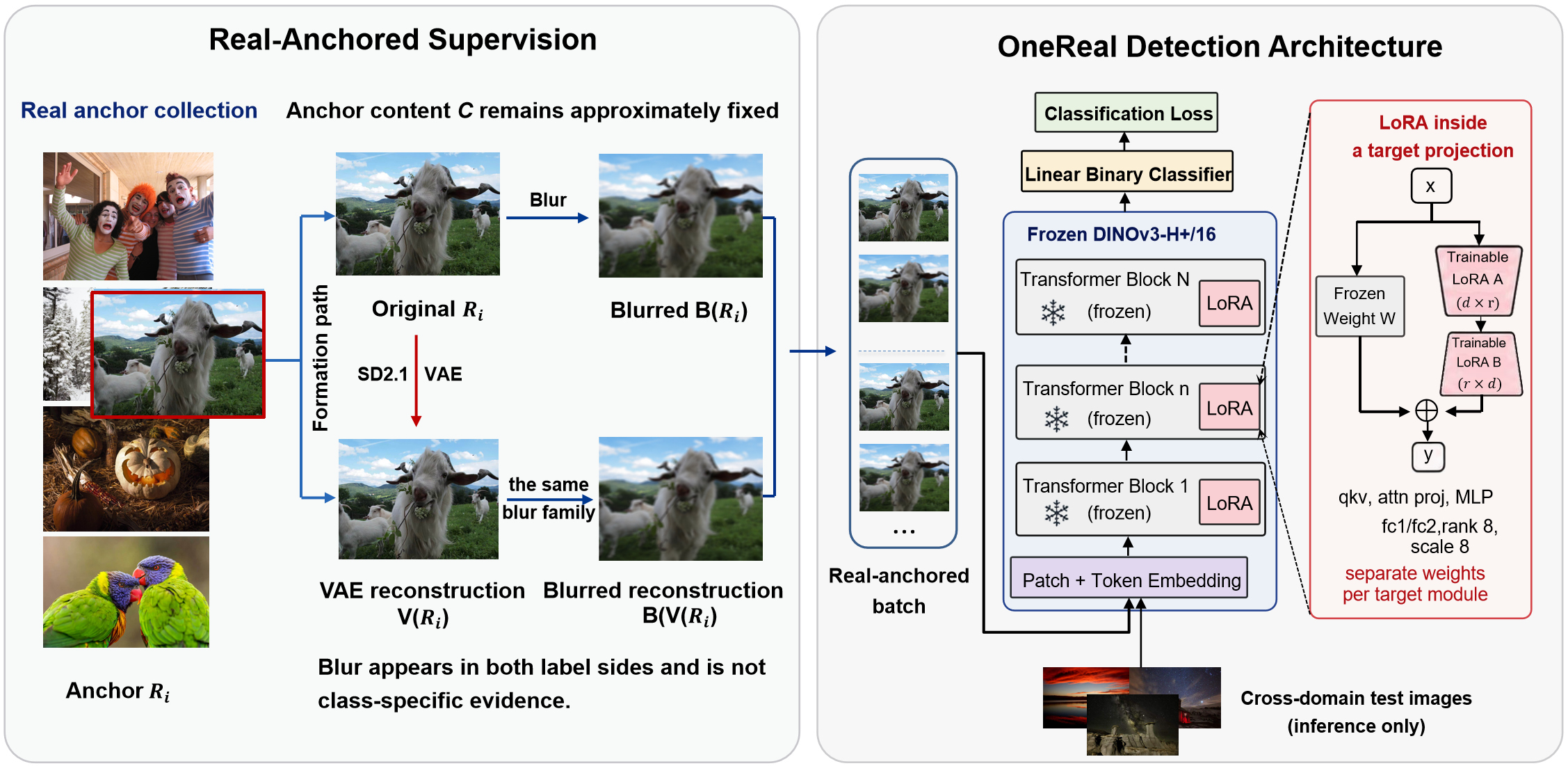}
\caption{\textbf{OneReal architecture and real-anchored supervision}. The
\textbf{Real-Anchored Supervision} panel constructs real-preserving and
artifact-bearing views around a shared real-image anchor, with label-symmetric
blur coverage. The \textbf{OneReal Detection Architecture} panel trains rank-8
LoRA adapters and a linear $1280\!\rightarrow\!2$ classifier on top of a frozen
DINOv3-H+/16 backbone using cross-entropy; test images are classified
individually at inference.}
\label{fig:onereal_overview}
\end{figure*}

We address this ambiguity with \textbf{OneReal}, a real-anchored supervision
strategy that constructs training examples for both classes around a common real
image. As illustrated in Figure~\ref{fig:onereal_overview},
\textbf{Real-Anchored Supervision} ties two formation paths to the same source
content and places the same blur family on both sides of the binary task. We
refer to this label-symmetric blur coverage as \emph{matched blur}. It prevents
blur presence from becoming a class-exclusive cue, while VAE reconstruction
defines the label-changing formation path. The \textbf{OneReal Detection
Architecture} classifies each view with sample-wise cross-entropy, while
training retains anchor-based grouping. The anchor relation organizes
supervision but is not required at inference.

The choice of shared observation change remains important even with source
content matched. Blur attenuates image detail while retaining the original or
reconstructed formation path, exposing both intact and detail-attenuated views
to each label. OneReal reaches 96.32\% accuracy and 98.48\% average precision
across six benchmark families. Controlled ablations compare matched blur with
equal-count noise substitutions and added JPEG or latent-Gaussian branches,
separating operator choice from increased view count. The results favor matched
blur in aggregate accuracy while revealing ACC/AP tradeoffs among view designs.
Random rotations complement matched blur by exposing both labels to orientation
changes while preserving their formation-path roles.

Complementary update-matched H+ comparisons characterize the feature geometry
accompanying the four-view blur-and-rotation gain over unrotated two-view
training. NF4-QLoRA preserves this transfer gain while reducing deployment
storage and inference memory, extending the recipe to memory-constrained
settings.

Our contributions are:
\begin{itemize}
    \item We propose OneReal, a four-view real-anchored supervision construction
    that combines real-preserving and artifact-bearing formation paths with
    label-symmetric blur coverage and rotation augmentation, enabling detector training from a compact
    real-image collection.
    \item We demonstrate transfer across six benchmark families and identify
    matched blur as an effective view-design choice through equal-count noise
    substitutions and added-view controls.
    \item We characterize the H+ feature geometry accompanying four-view
    training under update-matched conditions and show that NF4-QLoRA retains
    its transfer gain with reduced deployment storage and inference memory.
\end{itemize}

\section{Related Work}

\textbf{Artifact cues and transferable representations.}
AI-generated image detectors draw on both forensic traces and transferable
representations. Artifact-oriented methods exploit frequency statistics,
upsampling traces, local texture, or patch-level patterns left by generative
pipelines
\cite{wang2020cnn,frank2020leveraging,durall2020watch,chai2020makes,tan2024rethinking,zhong2023patchcraft}.
Other methods build on CLIP and related pretrained
features, with later work refining detector training, combining global and local
evidence, or introducing category-common prompts
\cite{ojha2023towards,radford2021learning,cozzolino2024raising,yan2024sanity,tan2025c2p}.
OneReal complements both directions by changing the construction of labeled
training views rather than prescribing a new forensic feature or backbone.

\textbf{Reconstruction-based detection and training.}
Reconstruction has been used both as a detection representation and as a
mechanism for constructing training samples. DIRE represents an image through
pixel-space diffusion reconstruction error, whereas LaRE$^2$ uses latent
reconstruction error to guide feature refinement
\cite{wang2023dire,luo2024lare2}. DRCT generates hard samples through diffusion
reconstruction and combines contrastive and classification losses
\cite{chen2024drct}. OneReal uses a VAE round trip to construct an
artifact-bearing, fake-labeled path from a real anchor. The reconstructed image
itself enters classification training alongside the original and their blurred
views; no reconstruction-error input or pairwise objective is needed. The VAE
materializes training views and is absent at inference.

\textbf{Alignment, transformations, and training coverage.}
Dataset construction can also control the shortcut opportunities available
during training. Aligned datasets pair real images with LDM autoencoder
reconstructions to reduce differences in semantic content, resolution, and file
format \cite{rajan2024aligned}. DDA fuses real and reconstructed pairs in the
pixel and frequency domains \cite{chen2025dual}, while SAFE studies image
transformations as a means of improving detector generalization
\cite{li2024improving}. These aligned-data methods share OneReal's
source-matching perspective. Aligned also studies synchronized batch-level
augmentation and includes random blur in training. OneReal explicitly retains
both unblurred and blurred views on each label side and compares equal-count
operator substitutions with added-view controls. The distinction lies in the
four-view construction and its evaluation, rather than source matching or blur
augmentation alone.

Broader data coverage offers another route to transfer. GenImage provides a
million-scale benchmark, while Community Forensics trains detectors with outputs
from thousands of generators \cite{zhu2023genimage,park2025community}. OneReal
instead studies compact real-image supervision, organizing 7,000 MSCOCO anchors
into controlled formation paths rather than expanding training coverage through
generator count.

\textbf{Low-rank and quantized adaptation.}
LoRA trains low-rank updates while freezing pretrained weights
\cite{hu2022lora}. QLoRA combines such updates with a frozen 4-bit backbone
\cite{dettmers2023qlora}. We apply NF4 quantization to DINOv3 and train adapters
and a classification head with the same real-anchored supervision. The
comparison tests whether the four-view transfer gain survives reduced weight
precision; representation geometry is analyzed separately in BF16.

\section{Method}

\subsection{OneReal Architecture}

OneReal constructs a source-matched training set and learns a detector from its
labeled views. Figure~\ref{fig:onereal_overview} connects these two stages. In the
\textbf{Real-Anchored Supervision} panel, each real anchor is used to construct
four labeled views. The original and blurred views are real-preserving, while
the SD2.1-VAE and blurred-VAE views are artifact-bearing. This construction
keeps the source content approximately fixed and gives the selected blur family
label-symmetric coverage. The label distinguishes the two formation paths,
while blur varies the observation within each path.

In the \textbf{OneReal Detection Architecture} panel, views are loaded in anchor
groups and classified individually. The classifier receives neither anchor
identity nor a paired-image representation, and training uses no auxiliary
pairwise loss. A frozen DINOv3-H+/16
backbone provides features, while rank-8 LoRA adapters and a linear head are
trained with cross-entropy. At inference, a single image receives a real/fake
prediction without an anchor or reconstructed counterpart.

\subsection{Formulation and Design Principle}

To distinguish the label-bearing formation path from source and observation
factors, we use the operational decomposition
\cite{geirhos2020shortcut,rajan2024aligned,chen2025dual}
\begin{equation}
    x = F(C,P,N),
\label{eq:operational_decomposition}
\end{equation}
where $C$ denotes semantic content and source capture, $P$ denotes the formation
path, and $N$ denotes delivery or observation factors such as blur, resizing, or
compression. $F$ denotes image formation under these factors.
Equation~\eqref{eq:operational_decomposition} specifies which factors the
construction controls, rather than a generative model to be fitted.

The original path is real-preserving and the reconstruction path
artifact-bearing, giving the binary label $Y$ the design target $Y=h(P)$ within
this construction.
Shared observation changes
should preserve this path label. Unpaired training can instead make content and
observation factors predictive of the class:

\begin{equation}
    p_{\mathrm{tr}}(C,N\mid Y=\mathrm{real})
    \neq p_{\mathrm{tr}}(C,N\mid Y=\mathrm{fake}).
\end{equation}
Such correlations permit shortcuts based on collection source, semantics, or
processing history. OneReal controls these opportunities by anchoring both
labels to one source image and covering the selected observation operator on
both sides. Anchoring reduces content imbalance; symmetric coverage removes
operator presence as a class-exclusive cue. The operator's effect on the
remaining formation evidence is evaluated through view ablations.

\subsection{Real-Anchored Supervision}

Let the set of real MSCOCO anchors \cite{lin2014microsoft} be
\begin{equation}
    \mathcal{R}=\{x_i^r\}_{i=1}^{7000},
\end{equation}
where each $x_i^r$ is a real-image anchor. Its SD2.1-VAE reconstruction is
\cite{rombach2022high}
\begin{equation}
    x_i^v = v(x_i^r),
\end{equation}
where $v(\cdot)$ uses the posterior mode for one VAE encode--decode pass. The source-matched pair
$(x_i^r,x_i^v)$ contrasts a real-preserving, real-labeled original path with an
artifact-bearing, fake-labeled reconstruction path.
Here the fake label identifies a reconstruction-derived training proxy: the
content remains anchored to a photograph, while its formation path changes.
Cross-generator evaluation tests whether this proxy supplies transferable
detection evidence.

The final training recipe adds label-symmetric blur coverage, referred to as
matched blur, to both paths:
\begin{align}
    \mathcal{V}^{+}(x_i^r) &= \{x_i^r,\; b(x_i^r)\},\\
    \mathcal{V}^{-}(x_i^r) &= \{x_i^v,\; b(x_i^v)\},
\end{align}
where $b(\cdot)$ is Gaussian blur with radius sampled from
$\mathcal{U}(0.5,3.0)$ during view materialization. Matched blur denotes the same
operator family and label coverage, not identical radii for every real/VAE pair.
The same blur family is used for the paired spectral diagnostic
in Figure~\ref{fig:spectral_evidence}. The superscripts indicate the real ($+$)
and fake ($-$) label sides; in figures and tables, we use the shorthand
$R$, $V$, and $B(\cdot)$ for $x^r$, $x^v$, and $b(\cdot)$. The resulting label assignment is
\begin{align}
    y(x_i^r)
    &=
    y\!\left(b(x_i^r)\right)
    =
    \mathrm{real}, \\
    y(x_i^v)
    &=
    y\!\left(b(x_i^v)\right)
    =
    \mathrm{fake}.
\end{align}
These labels distinguish the original and VAE reconstruction paths within the
constructed neighborhood. Each path includes an unblurred and a blurred view,
so blur presence is balanced across labels within every quartet.

The labels encourage two prediction behaviors. First, predictions should remain
consistent within each formation path under blur:
\begin{align}
    s_\theta\!\left(b(x_i^r)\right)
    &\approx
    s_\theta(x_i^r), \\
    s_\theta\!\left(b(x_i^v)\right)
    &\approx
    s_\theta(x_i^v)
\end{align}
where $s_\theta(x)=p_\theta(Y=\mathrm{fake}\mid x)$.
Second, the original and VAE paths should remain separable under both clean and
blurred observation conditions:
\begin{align}
    s_\theta(x_i^v)
    &>
    s_\theta(x_i^r),\\
    s_\theta\!\left(b(x_i^v)\right)
    &>
    s_\theta\!\left(b(x_i^r)\right).
\end{align}
These relations are prediction targets, not additional losses or hard
constraints. The ablations evaluate the construction's transfer performance.

Each of the 7,000 anchors yields two views per label, giving 28,000 training
images with 14,000 per class (Table~\ref{tab:views}). Anchor correspondence
organizes view construction and training groups; each classifier input and
cross-entropy term concerns one image.
No separately collected fake
corpus, generator-identity labels, or paired inference is required.

\begin{table}[t]
\caption{The OneReal training construction. Each row contains 7,000 images
derived from the same anchor file list. The label is determined by the
formation path, while the selected blur family has label-symmetric coverage.}
\label{tab:views}

\centering
\setlength{\tabcolsep}{3pt}
\renewcommand{\arraystretch}{1.06}
\begin{adjustbox}{max width=\columnwidth}
\begin{tabular}{lll}
\toprule
View & Formation path & Label role \\
\midrule
Anchor & original MSCOCO photograph & real-preserving \\
Real view & anchor $\rightarrow$ blur & real-preserving \\
Fake view & anchor $\rightarrow$ SD2.1 VAE & artifact-bearing \\
Fake view & anchor $\rightarrow$ SD2.1 VAE $\rightarrow$ blur & artifact-bearing \\
\bottomrule
\end{tabular}
\end{adjustbox}

\end{table}

\subsection{Training Objective and Inference}

The full OneReal training set is the union of the four labeled views around all
anchors:
\begin{align}
 \mathcal{D}_{\mathrm{OR}}
 &= \bigcup_i \Bigl[
 \mathcal{V}^{+}(x_i^r)\!\times\!\{\mathrm{real}\}
 \;\cup\;
 \mathcal{V}^{-}(x_i^r)\!\times\!\{\mathrm{fake}\}
 \Bigr], \\
 \mathcal{L}_{\mathrm{CE}}
 &= -\mathbb{E}_{(x,y)\sim\mathcal{D}_{\mathrm{OR}}}
    \log p_\theta(y\mid x).
\end{align}
The constructed labels and cross-entropy provide the supervision, without
pairwise consistency, reconstruction-error, adversarial, or contrastive losses.
The implementation sums the real-side and fake-side mean cross-entropies. With
two views per side, this equals twice the union mean above.

OneReal uses a frozen DINOv3-H+/16 backbone
\cite{simeoni2025dinov3}. Rank-8 LoRA adapters with scaling factor 8 are inserted
in attention $qkv$/projection and MLP $fc1$/$fc2$ projections
\cite{hu2022lora}. The pooled 1280-dimensional representation is passed to a
linear $1280\!\rightarrow\!2$ classifier. LoRA dropout is 0.1, and the adapters
and head contain 3.62M trainable parameters. We train for 10 epochs with AdamW,
learning rate $10^{-5}$, weight decay 0.05, and two anchor groups per step.
Images are resized to a 256-pixel short side and randomly cropped to
$224\!\times\!224$ before ImageNet normalization. Real-side views use
independent crops; both fake-side views reuse the last real-side crop.
A $90^\circ$ rotation is sampled per label-side group with probability 0.1 and
per view with probability 0.2. Applied on both label sides, these rotations
broaden orientation coverage while retaining the original or reconstructed
formation path. Thus sample-wise classification coexists with grouped sampling
and coupled augmentations.
The checkpoint stores the task-specific tensors. At inference, the backbone
and classifier process each image once for a real/fake prediction.

For quantized adaptation, we encode the frozen transformer linear weights in
4-bit NormalFloat (NF4), using groups of 64 weights and double quantization
\cite{dettmers2023qlora}. The remaining frozen parameters use BF16. LoRA
parameters and the classifier remain FP32, with BF16 computation. Quantization
changes the stored backbone weights while preserving the four-view labels,
cross-entropy objective, and single-image inference interface. We also evaluate
post-training NF4 quantization of a BF16-trained model, keeping its adapters and
head, to distinguish quantized training from direct conversion.

\subsection{View-Design Criteria}

A useful candidate view should preserve anchor content, have a clear label
role, and avoid class-exclusive observation traces. Heavy editing can break
correspondence, asymmetric degradation can create shortcuts, and shared
operations can attenuate useful reconstruction evidence. Vicinal-risk and
invariant-risk reasoning provide design analogies
\cite{chapelle2000vicinal,arjovsky2019invariant}; the objective remains
cross-entropy. We test these criteria through matched and asymmetric
blur-to-noise substitutions and added JPEG or latent-Gaussian views.

\section{Experiments}

\subsection{Protocol}

We evaluate Chameleon \cite{yan2024sanity}, AIGIBench \cite{li2025artificial},
WildRF \cite{cavia2024real}, SynthWildX \cite{cozzolino2024raising}, DRCT-2M
\cite{chen2024drct}, and AIGCDetect \cite{zhong2023patchcraft} on a fixed
285,932-image manifest containing 106,844 real and 179,088 fake images.
AIGIBench comprises SocialRF and ComAI; WildRF contains Facebook, Reddit, and
Twitter subsets.

AIGCDetect contains 17 paired real/fake generator subsets. DRCT-2M uses 5,000
shared real images and 16 fake subsets covering diffusion models, refiners,
inpainting, accelerated sampling, and ControlNet. Their generator-level results
are expanded in Table~\ref{tab:generator_breakdown}.

We report accuracy (ACC) at the two-logit argmax and average precision (AP)
using fake-class softmax scores, with fake as the positive evaluation class.
Evaluation resizes the short side to 256 pixels and center-crops to
$224\!\times\!224$. Six weights the six
benchmark families equally, using the AIGIBench macro average. Hard4 averages
Chameleon, SocialRF, ComAI, and WildRF to emphasize open-scene and social-media
shifts. For SynthWildX and DRCT-2M, AP is computed on the combined real and
generator-specific fake pools. The supplement reports dataset subset compositions and SynthWildX side-specific
accuracies, distinct from the family-level Six summary.
The OneReal main result and seed summaries follow the Hard4-based epoch-selection
rule described in the supplement. The update-matched analyses instead use the
fixed epoch-five checkpoint.

All methods use the same test images and binary labels, with architecture-specific
normalization and tensor interfaces. Main-table superscripts distinguish
original-author public checkpoints (O), local retraining of the original
architecture or official training entry (R), and DINOv3-H+/16 backbone
adaptations (A). R generally uses 7,000 MSCOCO real images and paired
SD2.1-VAE-JPEG views; A retains each method's head, loss, and view construction.
The adapted rows provide the closest backbone- and source-matched comparisons.
Their JPEG processing, view recipes, and training budgets differ from OneReal;
the view ablations provide the more direct construction-level comparisons.
Per-method training data, epoch policies, and architectures are detailed in the
supplement. Baseline scores describe individual checkpoints; controlled OneReal
ablations additionally measure training-seed variation.

\begin{table*}[t]
\caption{Cross-benchmark ACC/AP (\%). AIGI: AIGIBench macro;
D3/CX/CF: DINOv3/ConvNeXt/Community Forensics. O/R/A follow the protocol above.
Bold/underline mark best/second-best. OneReal uses the final four-view checkpoint.}
\label{tab:main_results}

\centering
\small
\setlength{\tabcolsep}{1.8pt}
\renewcommand{\arraystretch}{1.0}
\begin{adjustbox}{max width=\textwidth}
\begin{tabular}{lcccccccccc}
\toprule
Method & Cham. & Social & ComAI & AIGI & Wild & Synth & DRCT & AIGCD & Six & Hard4 \\
\midrule
AIDE-D3$^{\mathrm A}$ \cite{yan2024sanity} & 48.8/55.0 & 65.6/68.2 & 56.6/62.4 & 61.1/65.3 & 66.3/71.8 & 64.7/87.8 & 81.5/99.5 & 74.6/80.7 & 66.2/76.7 & 59.3/64.4 \\
AIDE-arch$^{\mathrm R}$ \cite{yan2024sanity} & 35.5/32.1 & 50.8/52.6 & 20.9/32.5 & 35.9/42.5 & 50.7/52.2 & 36.8/82.3 & 71.4/99.3 & 51.3/58.8 & 47.0/61.2 & 39.5/42.4 \\
Aligned$^{\mathrm R}$ \cite{rajan2024aligned} & 69.8/73.1 & 61.4/71.5 & 70.8/78.7 & 66.1/75.1 & 63.7/75.0 & 68.6/91.8 & 81.6/99.8 & 61.1/71.5 & 68.5/81.1 & 66.4/74.6 \\
DRCT-D3$^{\mathrm A}$ \cite{chen2024drct} & 88.5/92.7 & \textbf{96.1}/\textbf{98.1} & 88.7/95.0 & \underline{92.4}/\underline{96.5} & \underline{94.4}/\underline{98.8} & 86.7/98.2 & 97.2/\textbf{100.0} & \underline{96.5}/99.2 & 92.6/97.6 & \underline{91.9}/96.1 \\
DRCT-CX$^{\mathrm R}$ \cite{chen2024drct} & 58.4/55.1 & 72.3/82.1 & 64.5/71.1 & 68.4/76.6 & 73.4/82.4 & 81.4/95.7 & 81.8/\textbf{100.0} & 73.0/87.3 & 72.7/82.8 & 67.2/72.7 \\
DRCT-CLIP$^{\mathrm R}$ \cite{chen2024drct} & 54.1/74.8 & 52.5/54.7 & 57.3/80.5 & 54.9/67.6 & 50.3/53.2 & 71.2/78.3 & 86.8/99.4 & 77.5/83.5 & 65.8/76.1 & 53.5/65.8 \\
NPR$^{\mathrm O}$ \cite{tan2024rethinking} & 59.9/51.7 & 54.8/56.2 & 55.1/57.8 & 55.0/57.0 & 62.5/65.9 & 51.0/77.1 & 21.2/90.7 & 82.4/86.5 & 55.3/71.5 & 58.1/57.9 \\
NPR$^{\mathrm R}$ \cite{tan2024rethinking} & 46.7/48.9 & 50.6/51.3 & 35.2/41.7 & 42.9/46.5 & 50.2/49.9 & 42.3/82.7 & 61.2/99.1 & 49.1/50.8 & 48.7/63.0 & 45.7/48.0 \\
SAFE$^{\mathrm O}$ \cite{li2024improving} & 59.2/50.6 & 58.4/66.0 & 54.5/61.2 & 56.5/63.6 & 65.0/75.2 & 24.2/74.8 & 23.6/95.9 & 95.5/99.0 & 54.0/76.5 & 59.3/63.2 \\
SAFE$^{\mathrm R}$ \cite{li2024improving} & 43.6/42.1 & 46.6/51.2 & 41.5/38.8 & 44.1/45.0 & 42.6/49.6 & 76.3/85.0 & 75.1/99.1 & 50.1/52.0 & 55.3/62.1 & 43.6/45.4 \\
C2P-CLIP$^{\mathrm R}$ \cite{tan2025c2p} & 56.7/40.7 & 51.5/67.4 & 48.5/39.4 & 50.0/53.4 & 51.9/61.8 & 27.2/87.3 & 16.2/99.0 & 49.8/46.1 & 42.0/64.7 & 52.2/52.3 \\
DDA-D3$^{\mathrm A}$ \cite{chen2025dual} & \underline{89.4}/\underline{94.9} & 88.7/94.4 & \underline{91.1}/\underline{97.2} & 89.9/95.8 & 92.8/98.2 & \underline{93.8}/\underline{98.3} & \underline{97.7}/\textbf{100.0} & 96.4/\textbf{99.6} & \underline{93.3}/\underline{97.8} & 90.5/\underline{96.2} \\
CF$^{\mathrm O}$ \cite{park2025community} & 74.1/81.4 & 75.8/89.0 & 69.6/86.9 & 72.7/88.0 & 81.9/94.8 & 62.5/95.7 & 82.6/99.9 & 94.8/99.0 & 78.1/93.1 & 75.3/88.0 \\
\rowcolor{blue!8}
OneReal (ours) & \textbf{92.3}/\textbf{95.3} & \underline{94.6}/\underline{97.6} & \textbf{93.9}/\textbf{97.3} & \textbf{94.3}/\textbf{97.5} & \textbf{98.3}/\textbf{99.8} & \textbf{96.4}/\textbf{98.7} & \textbf{99.0}/\textbf{100.0} & \textbf{97.6}/\textbf{99.6} & \textbf{96.3}/\textbf{98.5} & \textbf{94.8}/\textbf{97.5} \\
\bottomrule
\end{tabular}
\end{adjustbox}

\end{table*}

\subsection{Main Results}

OneReal leads the evaluated detectors in aggregate ACC/AP on both Six and
Hard4 (Table~\ref{tab:main_results}). Against the closest DINOv3-adapted
baseline, DDA-D3, it improves ACC on all six families, with the largest gain
on WildRF. Gains on the heterogeneous open-scene and social-media benchmarks
extend beyond DRCT-2M's near-saturated AP, indicating broader transfer rather
than improvement confined to clean generated images. AP differences are
smaller, and DRCT-D3 remains stronger on SocialRF.

\begin{table*}[t]
\caption{Generator-level OneReal results (\%), with per-subset sample counts detailed in the supplement.
AIGCDetect reports ACC/AP. DRCT-2M reports R.Acc for Real and F.Acc for generators. WFR: WhichFaceIsReal; Ref./Inp./Ctrl: refiner/inpainting/ControlNet.}
\label{tab:generator_breakdown}
\centering
\small
\setlength{\tabcolsep}{1.5pt}
\renewcommand{\arraystretch}{1.04}
\begin{adjustbox}{max width=\textwidth}
\begin{tabular}{l*{17}{c}}
\toprule
\multicolumn{18}{l}{\textbf{(a) AIGCDetect: paired real/fake generator subsets}} \\
\midrule
Metric & ADM & DALL-E2 & GLIDE & Midj. & VQDM & \makecell{Big\\GAN} & \makecell{Cycle\\GAN} & \makecell{Gau\\GAN} & \makecell{Pro\\GAN} & SDXL & SD1.4 & SD1.5 & \makecell{Star\\GAN} & \makecell{Style\\GAN} & \makecell{Style\\GAN2} & WFR & Wukong \\
\midrule
OneReal ACC & 94.9 & 98.2 & 99.1 & 91.4 & 99.4 & 99.6 & 96.8 & 99.5 & 95.5 & 99.3 & 99.6 & 99.5 & 95.9 & 96.8 & 96.8 & 97.6 & 99.6 \\
\rowcolor{blue!6}
OneReal AP & 98.7 & 99.9 & 100.0 & 98.7 & 100.0 & 100.0 & 99.6 & 100.0 & 100.0 & 100.0 & 100.0 & 100.0 & 99.8 & 99.6 & 99.6 & 100.0 & 100.0 \\
\midrule
\multicolumn{18}{l}{\textbf{(b) DRCT-2M: shared real pool and separate generated-image subsets}} \\
\midrule
Subset & Real & LDM & SD1.4 & SD1.5 & SD2.1 & SDXL & \makecell{SDXL\\Ref.} & \makecell{SD1\\Inp.} & \makecell{SD2\\Inp.} & \makecell{SDXL\\Inp.} & \makecell{SD\\Turbo} & \makecell{SDXL\\Turbo} & \makecell{LCM\\SD1.5} & \makecell{LCM\\SDXL} & \makecell{Ctrl\\SD1.5} & \makecell{Ctrl\\SD2.1} & \makecell{Ctrl\\SDXL} \\
\midrule
\rowcolor{blue!6}
OneReal side ACC & 98.9 & 100.0 & 99.1 & 98.8 & 98.4 & 96.0 & 100.0 & 98.6 & 99.0 & 95.6 & 99.7 & 99.5 & 100.0 & 99.9 & 100.0 & 99.9 & 99.9 \\
\bottomrule
\end{tabular}
\end{adjustbox}
\end{table*}

Table~\ref{tab:generator_breakdown} shows more errors on ADM and Midjourney
despite high AP, versus near-saturation on Stable Diffusion subsets.
DRCT-2M's remaining errors concentrate more on SDXL base and inpainting.
The supplement retains the corresponding per-generator sample counts.

\subsection{View Ablations}
\label{sec:ablations}

Equal-count substitutions favor matched blur (Table~\ref{tab:view_ablation}).
At seed 42, replacing blur with noise on both labels lowers Six ACC by 1.70
points and Hard4 ACC by 2.77 points with class balance and view count fixed.
One-sided substitutions also reduce accuracy. The anchor--VAE pair alone
performs worse than the quartet, supporting shared observation coverage in
addition to source matching.

\begin{figure*}[!t]
\centering
\includegraphics[width=0.86\textwidth]{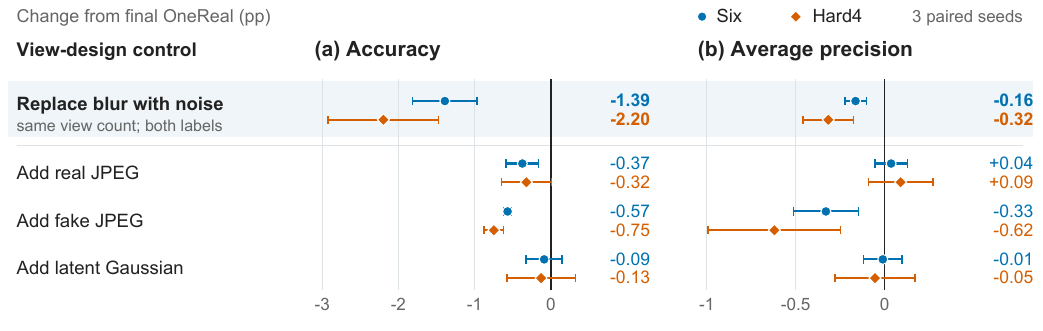}
\caption{\textbf{Matched blur improves mean accuracy over equal-count noise.}
Points are mean paired changes from final OneReal (zero) in percentage points;
whiskers are sample standard deviations across seeds 42, 13, and 77.
The shaded row replaces blur with noise on both labels at fixed view count.
Other rows add JPEG or latent-Gaussian views and show ACC/AP tradeoffs.}
\label{fig:view_seed_deltas}
\end{figure*}

\begin{table}[t]
\caption{View-design ablations (ACC/AP, seed 42). $R$ is a real anchor, $V$ its
VAE reconstruction, and $B/N/J$ denote blur, additive noise, and JPEG.
$V_z(R)=D(E(R)+\epsilon_z)$ is a fake-side latent-perturbation path. The slash
separates real/fake views; the displayed recipe or rotation switch is the changed factor.}
\label{tab:view_ablation}

\centering
\setlength{\tabcolsep}{3.2pt}
\renewcommand{\arraystretch}{1.04}
\begin{adjustbox}{max width=\columnwidth}
\begin{tabular}{llcc}
\toprule
Setting & Real / fake views & Six Avg. & Hard4 Avg. \\
\midrule
\rowcolor{blue!8}
OneReal & $R,B(R)\,/\,V,B(V)$ & \textbf{96.32}/98.48 & \textbf{94.79}/97.50 \\
$+$ symmetric noise & $R,B(R),N(R)\,/\,V,B(V),N(V)$ & 95.94/98.51 & 94.33/97.53 \\
blur $\rightarrow$ noise, both sides & $R,N(R)\,/\,V,N(V)$ & 94.62/98.31 & 92.02/97.21 \\
real-side blur $\rightarrow$ noise & $R,N(R)\,/\,V,B(V)$ & 94.56/97.84 & 91.68/96.16 \\
fake-side blur $\rightarrow$ noise & $R,B(R)\,/\,V,N(V)$ & 95.41/98.10 & 93.22/96.82 \\
without rotation & $R,B(R)\,/\,V,B(V)$ & 96.16/98.34 & 94.52/97.21 \\
$+$ real JPEG & $R,B(R),J(R)\,/\,V,B(V)$ & 95.95/98.48 & 94.27/97.49 \\
$+$ fake JPEG & $R,B(R)\,/\,V,B(V),J(V)$ & 95.81/98.05 & 93.90/96.67 \\
$+$ latent Gaussian & $R,B(R)\,/\,V,B(V),V_z(R)$ & 96.21/\textbf{98.50} & 94.51/\textbf{97.50} \\
Single real+fake view & $R\,/\,V$ & 92.00/97.75 & 89.64/96.46 \\
\bottomrule
\end{tabular}
\end{adjustbox}

\end{table}

Adding views is less effective than choosing their roles. Symmetric noise
expands the quartet but reduces accuracy, and JPEG additions also lower ACC.
The latent-Gaussian branch slightly improves ranking while weakening binary
decisions. These tradeoffs distinguish OneReal's selected neighborhood from a
generic increase in training-view count.

Rotation provides complementary geometric augmentation. At seed 42, enabling
the label-symmetric quarter-turns improves Six and Hard4 ACC by 0.16 and 0.27
points, respectively, with AP also improving on both summaries. The gain is
modest but positive on top of matched blur, supporting rotation as part of the
full recipe. Across seeds 42, 13, and 77, OneReal obtains
$96.21\pm0.10$ Six ACC versus $94.82\pm0.35$ for matched noise
(mean $\pm$ sample standard deviation). Figure~\ref{fig:view_seed_deltas}
shows the seed-paired changes, with matched-noise replacement producing the
largest mean ACC loss on both summaries.

The supplement also tests within-group correspondence without changing the
training-image multiset. Deranging the fake-side anchor association lowers
three-seed mean ACC by 0.64 points on Six and 0.85 on Hard4. Most transfer
performance remains, indicating a modest contribution from group organization
in addition to the matched class-conditional pools. This control changes
co-occurrence under the existing augmentation pipeline; it does not isolate
correspondence from crop coupling.

\subsection{Spectral Intervention Analysis}

\begin{figure*}[!t]
\centering
\includegraphics[width=0.82\textwidth]{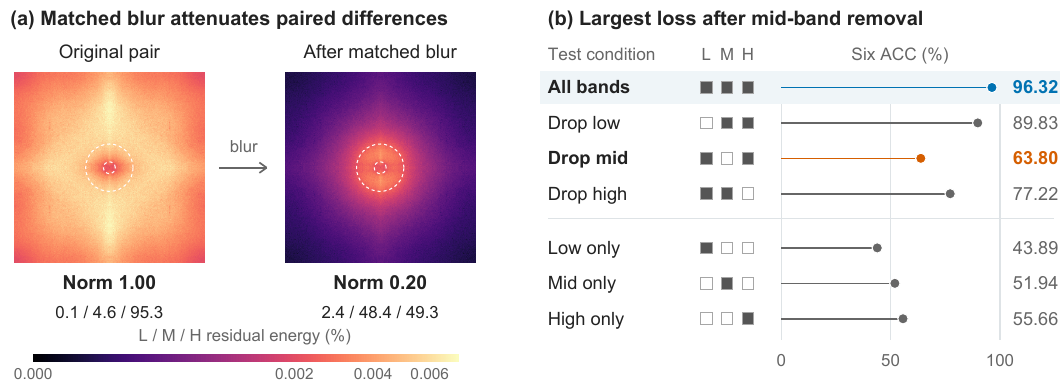}
\caption{\textbf{Spectral diagnostics of matched blur and detector response.}
(a) Heatmaps show
$|\mathbb{E}_i[\Delta_i^T]|$ over 7,000 anchors for identity and matched blur
$T$ sampled from $\mathcal{U}(0.5,3.0)$ on a shared color scale; circles mark
$r=16$ and $r=64$.
Here $\Delta_i^T=f(T(V_i))-f(T(R_i))$ and
$f(x)=\log(1+|\operatorname{DCT}(x)|)$. Numbers below the heatmaps give relative
difference norms and low/mid/high residual energy shares. (b) Filled/empty
squares mark retained/removed bands; DC is always retained. These interventions are diagnostic;
frequency-specific attribution also requires distortion-matched controls.}
\label{fig:spectral_evidence}
\end{figure*}

Matched blur attenuates the mean real--VAE spectral difference and shifts its
remaining energy share from high toward middle frequencies
(Figure~\ref{fig:spectral_evidence}(a)). The larger relative mid-frequency
share describes redistribution within a weaker residual, rather than absolute
amplification. This exposes each label to both intact and detail-attenuated
formation evidence.

To measure detector sensitivity (Figure~\ref{fig:spectral_evidence}(b)), we apply
channel-wise orthonormal DCT interventions to all 285,932 test images after
resizing and cropping, retaining DC. Radial bands are low ($0<r\leq16$), mid
($16<r\leq64$), and high ($r>64$).
Removing the middle band causes the largest accuracy loss, while retaining a
single band leaves detection near chance (Figure~\ref{fig:spectral_evidence}(b)).
Low-band removal produces greater pixel distortion but a smaller accuracy loss
than mid- or high-band removal, so detector response does not track distortion
magnitude alone. Together, the paired spectra and detector responses support
complementary evidence across bands and an evidence-dropout interpretation of
matched blur. The supplement provides full metrics and distortion measurements.

\subsection{Representation Geometry and Adaptation}
\label{sec:representation_geometry}

We compare two- and four-view training on DINOv3-H+ and L to relate transfer
to feature change and class geometry. Conditions share 7,000 anchors,
pretrained weights, adapter and head initialization, and five epochs
totaling 17,500 updates. Two-view batches repeat $R,R,V,V$ without rotation;
four-view batches use $R,B(R),V,B(V)$ with group/per-view rotation probabilities
0.1/0.2. Thus input count is matched, and the comparison tests the complete
blur-and-rotation recipe. Both use rank-8 adapters including the patch-embedding
projection, constant AdamW learning rate $10^{-5}$, and weight decay 0.05.
These runs are separate from the main-table checkpoint.

At initialization and each epoch, we extract pre-classifier features from all
7,000 Real/VAE pairs using shared fixed crops and no rotation. Cosine drift for
class $c$ averages $1-\cos(z_i^{(0)},z_i^{(t)})$; the class RMS radius is measured
about its centroid and normalized by its initial value. Normalized class
separation is
\begin{equation}
 S^{(t)}=\frac{2\lVert\mu_R^{(t)}-\mu_V^{(t)}\rVert_2}
 {\sqrt{\operatorname{tr}(\Sigma_R^{(t)})}
 +\sqrt{\operatorname{tr}(\Sigma_V^{(t)})}},
\label{eq:onereal_normalized_separation}
\end{equation}
where $\mu_c$ and $\Sigma_c$ are the class mean and sample covariance. Features
follow the detector's native average pooling over patch tokens.

\begin{table}[t]
\caption{Feature geometry after five epochs in the paired BF16-LoRA
comparison. $d_R,d_V$ are mean cosine drift; $r_c/r_c^0$ is the class RMS
radius relative to initialization. $S$ is normalized class separation.
Each row uses all 7,000 Real/VAE pairs.}
\label{tab:representation_geometry}

\centering
\small
\setlength{\tabcolsep}{2.5pt}
\begin{adjustbox}{max width=\columnwidth}
\begin{tabular}{llrrrrr}
\toprule
Backbone & Views & $d_R$ & $d_V$ & $r_R/r_R^0$ & $r_V/r_V^0$ & $S$ \\
\midrule
H+ & 2 & 0.183 & 1.084 & 1.067 & 0.848 & 4.483 \\
H+ & 4 & 0.185 & 1.087 & 1.025 & 0.811 & 4.641 \\
L & 2 & 0.229 & 0.827 & 0.968 & 0.693 & 3.447 \\
L & 4 & 0.248 & 0.833 & 0.932 & 0.705 & 3.494 \\
\bottomrule
\end{tabular}
\end{adjustbox}

\end{table}

On H+, four views increase normalized separation by 3.5\% with similar final
cosine drift (Table~\ref{tab:representation_geometry}). The real-class radius
stays closer to initialization (1.025 versus 1.067), and the VAE class contracts
more (0.811 versus 0.848). L gains 1.4\% in separation but shows greater
real-class drift and weaker VAE contraction, indicating backbone-dependent
geometric changes.

Linear CKA \cite{kornblith2019similarity} measures CLS and mean patch-token
outputs at every block relative to initialization on 1,024 fixed images,
balanced across Open/Clean scenes and real/fake labels. Final mean patch-token
CKA over the deepest third is 0.481 for four-view H+ versus 0.470 for two
views; both CLS values round to 0.614. First-epoch VAE cosine drift is 0.902
versus 0.951. Checkpoints are spaced 3,500 updates apart.
On H+, similar endpoint drift and CKA thus coexist with greater class
separation.

\subsection{Transfer Under Quantized Adaptation}
\label{sec:quantized_adaptation}

We test whether the four-view gain survives NF4-QLoRA under the same
initialization, sample order, input count per update, and 17,500-update budget.
All variants use the epoch-five checkpoint and full test manifest.
Table~\ref{tab:quantized_transfer} includes direct NF4 conversion of the
four-view BF16 model to distinguish conversion from quantized adaptation.

\begin{table}[t]
\caption{Update-matched epoch-five ACC/AP (\%).
Two views omit rotation; four use matched blur and rotation. Direct NF4 retains
the BF16-trained adapters/head. Best values per backbone are bold, including
ties at displayed precision; text differences use full-precision values.}
\label{tab:quantized_transfer}

\centering
\small
\setlength{\tabcolsep}{3pt}
\begin{adjustbox}{max width=\columnwidth}
\begin{tabular}{llcc}
\toprule
Backbone & Training/deployment & Six ACC/AP & Hard4 ACC/AP \\
\midrule
H+ & 2-view BF16-LoRA & 93.6/97.7 & 90.4/96.1 \\
H+ & 4-view BF16-LoRA & 96.0/\textbf{98.4} & 94.3/97.2 \\
H+ & 2-view NF4-QLoRA & 94.1/97.9 & 91.2/96.5 \\
H+ & 4-view NF4-QLoRA & \textbf{96.1}/\textbf{98.4} & \textbf{94.4}/\textbf{97.3} \\
H+ & 4-view BF16-LoRA $\rightarrow$ NF4 & 95.7/98.3 & 93.5/97.0 \\
\midrule
L & 2-view BF16-LoRA & \textbf{91.8}/95.2 & 88.9/91.9 \\
L & 4-view BF16-LoRA & \textbf{91.8}/\textbf{97.2} & \textbf{90.8}/\textbf{95.3} \\
L & 2-view NF4-QLoRA & 91.1/94.6 & 87.9/91.0 \\
L & 4-view NF4-QLoRA & 91.1/96.7 & 90.3/94.7 \\
\bottomrule
\end{tabular}
\end{adjustbox}

\end{table}

For H+, four views improve Hard4 ACC by 3.85 points under BF16-LoRA and
3.21 points under NF4-QLoRA. Four-view QLoRA reaches 96.10/98.38 Six ACC/AP and
94.42/97.26 Hard4 ACC/AP, closely matching BF16's 96.03/98.35 and
94.27/97.24. Its Hard4 ACC exceeds direct NF4 conversion by 0.95 points.
On L, four views improve Hard4 ACC/AP under both precisions, but the quantized
four-view model remains below BF16. NF4-QLoRA matches BF16 most closely on H+.

\begin{table}[t]
\caption{Measured H+ deployment cost at batch one and $224\!\times\!224$
input on an RTX 3060 Laptop GPU. Storage sums the serialized frozen base,
adapters, and head. Peak GPU is PyTorch peak allocated memory, excluding
CUDA context and other processes. Latency is the median of 20 synchronized
measurements after five warmups.}
\label{tab:quantized_cost}

\centering
\small
\setlength{\tabcolsep}{3pt}
\begin{tabular}{lrrr}
\toprule
H+ four-view deployment & Storage & Peak GPU & Latency \\
 & (MiB) & (MiB) & (ms) \\
\midrule
BF16-LoRA & 1617.2 & 1639.6 & 31.0 \\
NF4-QLoRA & 430.3 & 477.2 & 44.0 \\
Direct NF4 & 430.3 & 477.2 & 43.9 \\
\bottomrule
\end{tabular}

\end{table}

On H+, NF4-QLoRA reduces storage by 73.4\% and peak allocated memory by
70.9\%. Median inference latency rises from 31.0 to 44.0\,ms on the tested GPU
(Table~\ref{tab:quantized_cost}).

\section{Discussion}

Source matching and shared observation coverage address different parts of
supervision design. The anchor controls source content, while the shared
operator determines which formation evidence remains under both labels.
Matched blur and matched noise are both label-symmetric, yet transfer differs.
Added noise or latent-Gaussian views can preserve AP while reducing ACC, so
useful coverage must be judged by both score ranking and binary decisions.
The supplement reports reconstruction-family sensitivity: SD1.x replacements
remain close to SD2.1, while SD3.5 weakens transfer under the same quartet.
Together, these controls identify the
formation proxy and shared observation operator as complementary design choices.

The H+ gain accompanies stronger VAE-class contraction and a real-class radius
closer to initialization, with similar final cosine drift. These training-anchor
measurements describe an association, not a cause of unseen-generator transfer.
Normalized separation can rise through contraction as well as centroid
displacement; the different radius response on L indicates backbone-dependent
adaptation. NF4 retains the H+ gain with lower memory and storage but higher
latency on the tested hardware, favoring capacity-constrained deployment.

\section{Conclusion}

OneReal turns a compact real-image collection into transferable supervision by
jointly organizing formation paths and label-symmetric blur coverage around
shared anchors. Matched blur outperforms the tested noise replacements in
aggregate accuracy, while extra branches do not consistently improve transfer.
These findings favor selecting views by their label roles
and retained formation evidence rather than view count alone. Complementary
H+ analyses associate the four-view gain with greater normalized class
separation and show that it persists under NF4-QLoRA with lower storage and
inference memory. A next step is to extend the reconstruction paths while
preserving anchor matching and shared observation controls.

\clearpage
{\small
\bibliographystyle{ieeenat_fullname}
\bibliography{references}

\begin{thebibliography}{30}
\providecommand{\natexlab}[1]{#1}
\providecommand{\url}[1]{\texttt{#1}}
\expandafter\ifx\csname urlstyle\endcsname\relax
  \providecommand{\doi}[1]{doi: #1}\else
  \providecommand{\doi}{doi: \begingroup \urlstyle{rm}\Url}\fi

\bibitem[Arjovsky et~al.(2019)Arjovsky, Bottou, Gulrajani, and
  Lopez-Paz]{arjovsky2019invariant}
Martin Arjovsky, L{\'e}on Bottou, Ishaan Gulrajani, and David Lopez-Paz.
\newblock Invariant risk minimization.
\newblock \emph{arXiv preprint arXiv:1907.02893}, 2019.

\bibitem[Cavia et~al.(2024)Cavia, Horwitz, Reiss, and Hoshen]{cavia2024real}
Bar Cavia, Eliahu Horwitz, Tal Reiss, and Yedid Hoshen.
\newblock Real-time deepfake detection in the real-world.
\newblock \emph{arXiv preprint arXiv:2406.09398}, 2024.

\bibitem[Chai et~al.(2020)Chai, Bau, Lim, and Isola]{chai2020makes}
Lucy Chai, David Bau, Ser-Nam Lim, and Phillip Isola.
\newblock What makes fake images detectable? {Understanding} properties that
  generalize.
\newblock In \emph{European Conference on Computer Vision}, pages 103--120,
  2020.

\bibitem[Chapelle et~al.(2000)Chapelle, Weston, Bottou, and
  Vapnik]{chapelle2000vicinal}
Olivier Chapelle, Jason Weston, L{\'e}on Bottou, and Vladimir Vapnik.
\newblock Vicinal risk minimization.
\newblock In \emph{Advances in Neural Information Processing Systems 13}, pages
  416--422, 2000.

\bibitem[Chen et~al.(2024)Chen, Zeng, Yang, and Yang]{chen2024drct}
Baoying Chen, Jishen Zeng, Jianquan Yang, and Rui Yang.
\newblock {DRCT}: Diffusion reconstruction contrastive training towards
  universal detection of diffusion generated images.
\newblock In \emph{Proceedings of the 41st International Conference on Machine
  Learning}, pages 7621--7639, 2024.

\bibitem[Chen et~al.(2025)Chen, Xi, Yan, Zhang, Wu, Xie, Chen, Xu, Guan, Yao,
  and Ding]{chen2025dual}
Ruoxin Chen, Junwei Xi, Zhiyuan Yan, Ke-Yue Zhang, Shuang Wu, Jingyi Xie, Xu
  Chen, Lei Xu, Isabel Guan, Taiping Yao, and Shouhong Ding.
\newblock Dual data alignment makes {AI}-generated image detector easier
  generalizable.
\newblock In \emph{The Thirty-ninth Annual Conference on Neural Information
  Processing Systems}, 2025.

\bibitem[Cozzolino et~al.(2024)Cozzolino, Poggi, Corvi, Nie{\ss}ner, and
  Verdoliva]{cozzolino2024raising}
Davide Cozzolino, Giovanni Poggi, Riccardo Corvi, Matthias Nie{\ss}ner, and
  Luisa Verdoliva.
\newblock Raising the bar of {AI}-generated image detection with {CLIP}.
\newblock In \emph{Proceedings of the IEEE/CVF Conference on Computer Vision
  and Pattern Recognition Workshops}, pages 4356--4366, 2024.

\bibitem[Dettmers et~al.(2023)Dettmers, Pagnoni, Holtzman, and
  Zettlemoyer]{dettmers2023qlora}
Tim Dettmers, Artidoro Pagnoni, Ari Holtzman, and Luke Zettlemoyer.
\newblock {QLoRA}: Efficient finetuning of quantized {LLMs}.
\newblock In \emph{Advances in Neural Information Processing Systems}, 2023.

\bibitem[Durall et~al.(2020)Durall, Keuper, and Keuper]{durall2020watch}
Ricard Durall, Margret Keuper, and Janis Keuper.
\newblock Watch your up-convolution: {CNN} based generative deep neural
  networks are failing to reproduce spectral distributions.
\newblock In \emph{Proceedings of the IEEE/CVF Conference on Computer Vision
  and Pattern Recognition}, pages 7890--7899, 2020.

\bibitem[Frank et~al.(2020)Frank, Eisenhofer, Schonherr, Fischer, Kolossa, and
  Holz]{frank2020leveraging}
Joel Frank, Thorsten Eisenhofer, Lea Schonherr, Asja Fischer, Dorothea Kolossa,
  and Thorsten Holz.
\newblock Leveraging frequency analysis for deep fake image recognition.
\newblock In \emph{International Conference on Machine Learning}, pages
  3247--3258, 2020.

\bibitem[Geirhos et~al.(2020)Geirhos, Jacobsen, Michaelis, Zemel, Brendel,
  Bethge, and Wichmann]{geirhos2020shortcut}
Robert Geirhos, J{\"o}rn-Henrik Jacobsen, Claudio Michaelis, Richard Zemel,
  Wieland Brendel, Matthias Bethge, and Felix~A Wichmann.
\newblock Shortcut learning in deep neural networks.
\newblock \emph{Nature Machine Intelligence}, 2\penalty0 (11):\penalty0
  665--673, 2020.

\bibitem[Hu et~al.(2022)Hu, Shen, Wallis, Allen-Zhu, Li, Wang, Wang, and
  Chen]{hu2022lora}
Edward~J. Hu, Yelong Shen, Phillip Wallis, Zeyuan Allen-Zhu, Yuanzhi Li, Shean
  Wang, Lu Wang, and Weizhu Chen.
\newblock {LoRA}: Low-rank adaptation of large language models.
\newblock In \emph{International Conference on Learning Representations}, 2022.

\bibitem[Kornblith et~al.(2019)Kornblith, Norouzi, Lee, and
  Hinton]{kornblith2019similarity}
Simon Kornblith, Mohammad Norouzi, Honglak Lee, and Geoffrey Hinton.
\newblock Similarity of neural network representations revisited.
\newblock In \emph{Proceedings of the 36th International Conference on Machine
  Learning}, pages 3519--3529, 2019.

\bibitem[Li et~al.(2025{\natexlab{a}})Li, Cai, Hao, Jiang, Hu, and
  Feng]{li2024improving}
Ouxiang Li, Jiayin Cai, Yanbin Hao, Xiaolong Jiang, Yao Hu, and Fuli Feng.
\newblock Improving synthetic image detection towards generalization: An image
  transformation perspective.
\newblock In \emph{Proceedings of the 31st ACM SIGKDD Conference on Knowledge
  Discovery and Data Mining V.1}, pages 2405--2414, 2025{\natexlab{a}}.

\bibitem[Li et~al.(2025{\natexlab{b}})Li, Yan, He, Zeng, Jiang, Xiong, and
  Fu]{li2025artificial}
Ziqiang Li, Jiazhen Yan, Ziwen He, Kai Zeng, Weiwei Jiang, Lizhi Xiong, and
  Zhangjie Fu.
\newblock Is artificial intelligence generated image detection a solved
  problem?
\newblock \emph{arXiv preprint arXiv:2505.12335}, 2025{\natexlab{b}}.

\bibitem[Lin et~al.(2014)Lin, Maire, Belongie, Hays, Perona, Ramanan, Dollar,
  and Zitnick]{lin2014microsoft}
Tsung-Yi Lin, Michael Maire, Serge Belongie, James Hays, Pietro Perona, Deva
  Ramanan, Piotr Dollar, and C.~Lawrence Zitnick.
\newblock Microsoft {COCO}: Common objects in context.
\newblock In \emph{European Conference on Computer Vision}, pages 740--755,
  2014.

\bibitem[Luo et~al.(2024)Luo, Du, Yan, and Ding]{luo2024lare2}
Yunpeng Luo, Junlong Du, Ke Yan, and Shouhong Ding.
\newblock {LaRE$^2$}: Latent reconstruction error based method for
  diffusion-generated image detection.
\newblock In \emph{Proceedings of the IEEE/CVF Conference on Computer Vision
  and Pattern Recognition}, pages 17006--17015, 2024.

\bibitem[Ojha et~al.(2023)Ojha, Li, and Lee]{ojha2023towards}
Utkarsh Ojha, Yuheng Li, and Yong~Jae Lee.
\newblock Towards universal fake image detectors that generalize across
  generative models.
\newblock In \emph{Proceedings of the IEEE/CVF Conference on Computer Vision
  and Pattern Recognition}, pages 24480--24489, 2023.

\bibitem[Park and Owens(2025)]{park2025community}
Jeongsoo Park and Andrew Owens.
\newblock Community forensics: Using thousands of generators to train fake
  image detectors.
\newblock In \emph{Proceedings of the IEEE/CVF Conference on Computer Vision
  and Pattern Recognition}, pages 8245--8257, 2025.

\bibitem[Radford et~al.(2021)Radford, Kim, Hallacy, Ramesh, Goh, Agarwal,
  Sastry, Askell, Mishkin, Clark, Krueger, and Sutskever]{radford2021learning}
Alec Radford, Jong~Wook Kim, Chris Hallacy, Aditya Ramesh, Gabriel Goh,
  Sandhini Agarwal, Girish Sastry, Amanda Askell, Pamela Mishkin, Jack Clark,
  Gretchen Krueger, and Ilya Sutskever.
\newblock Learning transferable visual models from natural language
  supervision.
\newblock In \emph{International Conference on Machine Learning}, pages
  8748--8763, 2021.

\bibitem[Rajan et~al.(2025)Rajan, Ojha, Schloesser, and Lee]{rajan2024aligned}
Anirudh~Sundara Rajan, Utkarsh Ojha, Jedidiah Schloesser, and Yong~Jae Lee.
\newblock Aligned datasets improve detection of latent diffusion-generated
  images.
\newblock In \emph{International Conference on Learning Representations}, 2025.

\bibitem[Rombach et~al.(2022)Rombach, Blattmann, Lorenz, Esser, and
  Ommer]{rombach2022high}
Robin Rombach, Andreas Blattmann, Dominik Lorenz, Patrick Esser, and Bjorn
  Ommer.
\newblock High-resolution image synthesis with latent diffusion models.
\newblock In \emph{Proceedings of the IEEE/CVF Conference on Computer Vision
  and Pattern Recognition}, pages 10684--10695, 2022.

\bibitem[Simeoni et~al.(2026)Simeoni, Vo, Seitzer, Baldassarre, Oquab, Jose,
  Khalidov, Szafraniec, Yi, Ramamonjisoa, Massa, Haziza, Wehrstedt, Wang,
  Darcet, Moutakanni, Sentana, Roberts, Vedaldi, Tolan, Brandt, Couprie,
  Mairal, Jegou, Labatut, and Bojanowski]{simeoni2025dinov3}
Oriane Simeoni, Huy~V. Vo, Maximilian Seitzer, Federico Baldassarre, Maxime
  Oquab, Cijo Jose, Vasil Khalidov, Marc Szafraniec, Seung~Eun Yi, Michael
  Ramamonjisoa, Francisco Massa, Daniel Haziza, Luca Wehrstedt, Jianyuan Wang,
  Timothee Darcet, Theo Moutakanni, Leonel Sentana, Claire Roberts, Andrea
  Vedaldi, Jamie Tolan, John Brandt, Camille Couprie, Julien Mairal, Herve
  Jegou, Patrick Labatut, and Piotr Bojanowski.
\newblock {DINOv3}.
\newblock \emph{Transactions on Machine Learning Research}, 2026.

\bibitem[Tan et~al.(2024)Tan, Zhao, Wei, Gu, Liu, and Wei]{tan2024rethinking}
Chuangchuang Tan, Yao Zhao, Shikui Wei, Guanghua Gu, Ping Liu, and Yunchao Wei.
\newblock Rethinking the up-sampling operations in {CNN}-based generative
  network for generalizable deepfake detection.
\newblock In \emph{Proceedings of the IEEE/CVF Conference on Computer Vision
  and Pattern Recognition}, pages 28130--28139, 2024.

\bibitem[Tan et~al.(2025)Tan, Tao, Liu, Gu, Wu, Zhao, and Wei]{tan2025c2p}
Chuangchuang Tan, Renshuai Tao, Huan Liu, Guanghua Gu, Baoyuan Wu, Yao Zhao,
  and Yunchao Wei.
\newblock {C2P-CLIP}: Injecting category common prompt in {CLIP} to enhance
  generalization in deepfake detection.
\newblock In \emph{Proceedings of the AAAI Conference on Artificial
  Intelligence}, pages 7184--7192, 2025.

\bibitem[Wang et~al.(2020)Wang, Wang, Zhang, Owens, and Efros]{wang2020cnn}
Sheng-Yu Wang, Oliver Wang, Richard Zhang, Andrew Owens, and Alexei~A. Efros.
\newblock {CNN}-generated images are surprisingly easy to spot... for now.
\newblock In \emph{Proceedings of the IEEE/CVF Conference on Computer Vision
  and Pattern Recognition}, pages 8695--8704, 2020.

\bibitem[Wang et~al.(2023)Wang, Bao, Zhou, Wang, Hu, Chen, and
  Li]{wang2023dire}
Zhendong Wang, Jianmin Bao, Wengang Zhou, Weilun Wang, Hezhen Hu, Hong Chen,
  and Houqiang Li.
\newblock {DIRE} for diffusion-generated image detection.
\newblock In \emph{Proceedings of the IEEE/CVF International Conference on
  Computer Vision}, pages 22445--22455, 2023.

\bibitem[Yan et~al.(2025)Yan, Li, Cai, Hao, Jiang, Hu, and Xie]{yan2024sanity}
Shilin Yan, Ouxiang Li, Jiayin Cai, Yanbin Hao, Xiaolong Jiang, Yao Hu, and
  Weidi Xie.
\newblock A sanity check for {AI}-generated image detection.
\newblock In \emph{International Conference on Learning Representations}, pages
  70702--70720, 2025.

\bibitem[Zhong et~al.(2023)Zhong, Xu, Li, Qian, and Zhang]{zhong2023patchcraft}
Nan Zhong, Yiran Xu, Sheng Li, Zhenxing Qian, and Xinpeng Zhang.
\newblock Patchcraft: Exploring texture patch for efficient {AI}-generated
  image detection.
\newblock \emph{arXiv preprint arXiv:2311.12397}, 2023.

\bibitem[Zhu et~al.(2023)Zhu, Chen, Yan, Huang, Lin, Li, Tu, Hu, Hu, and
  Wang]{zhu2023genimage}
Mingjian Zhu, Hanting Chen, Qiangyu Yan, Xudong Huang, Guanyu Lin, Wei Li,
  Zhijun Tu, Hailin Hu, Jie Hu, and Yunhe Wang.
\newblock {GenImage}: A million-scale benchmark for detecting {AI}-generated
  image.
\newblock In \emph{Advances in Neural Information Processing Systems}, pages
  77771--77782, 2023.

\end{thebibliography}
}

\clearpage
\onecolumn
\appendix
\begin{center}
  {\Large\bfseries OneReal: Real-Anchored Supervision for Generalizable AI-Generated Image Detection\par}
  \vspace{0.5em}Supplementary Material
\end{center}
\raggedbottom

\section{Dataset Composition}

Table~\ref{tab:dataset_composition} summarizes the real/fake composition of the 285,932-image evaluation manifest.

\begin{table}[H]
\centering
\caption{Evaluation dataset composition. AIGIBench and WildRF are shown by immediate subsets; SynthWildX and DRCT-2M are summarized by ALL rows for compactness.}
\label{tab:dataset_composition}
\setlength{\tabcolsep}{3.5pt}
\renewcommand{\arraystretch}{1.02}
\begin{tabular}{l l r r r}
\toprule
Family & Subset & Real & Fake & Total \\
\midrule
Chameleon & ALL & 14,863 & 11,170 & 26,033 \\
AIGIBench & SocialRF & 3,000 & 3,000 & 6,000 \\
AIGIBench & ComAI & 6,000 & 6,000 & 12,000 \\
AIGIBench & ALL & 9,000 & 9,000 & 18,000 \\
WildRF & facebook & 160 & 160 & 320 \\
WildRF & reddit & 750 & 750 & 1,500 \\
WildRF & twitter & 341 & 342 & 683 \\
WildRF & ALL & 1,251 & 1,252 & 2,503 \\
SynthWildX & ALL & 431 & 1,367 & 1,798 \\
DRCT-2M & ALL & 5,000 & 80,000 & 85,000 \\
AIGCDetect & ALL & 76,299 & 76,299 & 152,598 \\
\midrule
Total & Six families & 106,844 & 179,088 & 285,932 \\
\bottomrule
\end{tabular}
\end{table}

\section{Reproducibility Notes}

The implementation encodes fake as class index 0 and real as class index 1.
The data loader uses four workers and no gradient accumulation. Materialized
blur radii are recorded per image. Non-strict loading of the trainable-only
checkpoint preserves compatibility with historical full checkpoints. The
architecture, optimization settings, view construction, and crop/rotation
coupling are specified in the main paper and are not repeated here.

\section{Computing Environment}

The paper-facing run used one NVIDIA GeForce RTX 4090 with 24,564 MiB reported
device memory on Linux 6.17 (x86-64), Python 3.13.11, PyTorch 2.6.0 with CUDA
12.4, torchvision 0.21.0, timm 1.0.22, PEFT 0.18.1, Pillow 12.1.0,
scikit-learn 1.8.0, and PyYAML 6.0.3. Training seeds Python, NumPy, PyTorch, and
all visible CUDA devices. We report multiple training seeds because fixed seeds
do not by themselves imply bitwise identity across GPU architectures or library
versions.

\section{Data Availability}

The paper introduces no new benchmark. MSCOCO and all evaluated benchmark
families were obtained from their cited public author releases. The OneReal
training views are derivatives of the listed MSCOCO anchors. Source code and the
exact anchor list will be released upon publication; source images and benchmarks
remain governed by their providers' access and redistribution terms.

\section{Audit Summary}

The final training manifest contains 28,000 images. A conservative SHA1 audit
covering all 49,000 candidate views considered during the broader design sweep
and all 285,932 evaluation images finds zero exact train-test overlaps; the final
four-view subset therefore also has zero exact overlap. A 64-bit dHash scan over
the broader candidate-view pool at Hamming distance $\leq 3$ finds 241
train--test near-hit candidates. These are reported as perceptual-hash candidates,
not as confirmed semantic duplicates.

\section{Run Stability}

The main result uses seed 42; stability runs use seeds 13 and 77 under the
same Hard4-based epoch-selection rule over the 10 training epochs (selecting
the checkpoint by Hard4 performance, whereas the update-matched analyses in
Sections~4.5--4.6 use the fixed epoch-five checkpoint without epoch selection).
The per-seed results and complete ACC/AP
standard deviations are reported in Table~\ref{tab:samepool_correspondence}
alongside the correspondence control. Baseline scores are individual trained
checkpoints and do not estimate training-run variance for every method.

\section{Method and Baseline Protocols}

Table~\ref{tab:baseline_protocols} lists the comparison labels used in the main
paper.

\begin{table}[H]
\centering
\caption{Protocols for the main comparisons. O uses a public checkpoint released by the original authors; R locally retrains the original architecture or official entry; A locally retrains a backbone-adapted variant for controlled comparison.}
\label{tab:baseline_protocols}
\setlength{\tabcolsep}{4pt}
\renewcommand{\arraystretch}{0.98}
\begin{adjustbox}{max width=\linewidth}
\begin{tabular}{>{\raggedright\arraybackslash}p{0.16\linewidth} >{\raggedright\arraybackslash}p{0.20\linewidth} >{\raggedright\arraybackslash}p{0.27\linewidth} c c >{\raggedright\arraybackslash}p{0.25\linewidth}}
\toprule
Method & Backbone / architecture & Training data & Epochs & Label & Notes \\
\midrule
AIDE-D3$^{\mathrm A}$ & DINOv3-H+/16 + DCT/SRM & 7k MSCOCO real vs.\ SD2.1-VAE (JPEG) & 10 & A & DINOv3 backbone adaptation \\
AIDE-arch$^{\mathrm R}$ & AIDE original architecture & 7k MSCOCO real vs.\ SD2.1-VAE (JPEG) & 20 & R & original architecture, substituted pretrained source \\
Aligned$^{\mathrm R}$ & AlignedForensics & 7k MSCOCO real vs.\ SD2.1-VAE (JPEG) & early-stop & R & upstream training entry \\
DRCT-D3$^{\mathrm A}$ & DINOv3-H+/16 + LoRA & 7k MSCOCO real vs.\ SD2.1-VAE (JPEG) with DRCT views & 10 & A & backbone-matched DRCT \\
DRCT-CX$^{\mathrm R}$ & ConvNeXt-base & 7k MSCOCO real vs.\ SD2.1-VAE (JPEG) with DRCT views & 17 & R & original-architecture wrapper \\
DRCT-CLIP$^{\mathrm R}$ & CLIP ViT-L/14 & 7k MSCOCO real vs.\ SD2.1-VAE (JPEG) with DRCT views & 17 & R & original CLIP branch wrapper \\
NPR$^{\mathrm O}$ & ResNet-50 & official data recipe & -- & O & public author checkpoint \\
NPR$^{\mathrm R}$ & ResNet-50 & 7k MSCOCO real vs.\ SD2.1-VAE (JPEG) & 50 & R & official train.py / niter policy \\
SAFE$^{\mathrm O}$ & ResNet-50 & official data recipe & -- & O & public author checkpoint \\
SAFE$^{\mathrm R}$ & ResNet-50 & 7k MSCOCO real vs.\ SD2.1-VAE (JPEG) & 20 & R & official finetune entry \\
C2P-CLIP$^{\mathrm R}$ & CLIP ViT-L/14 & 7k MSCOCO real vs.\ SD2.1-VAE (JPEG) + captions & 10 & R & local reproduction, not an author checkpoint \\
DDA-D3$^{\mathrm A}$ & DINOv3-H+/16 + LoRA & 7k MSCOCO real vs.\ SD2.1-VAE (JPEG) & 10 & A & DINOv3 backbone adaptation \\
CF$^{\mathrm O}$ & ViT-S/16 & official broad generator corpus & -- & O & public author checkpoint \\
OneReal & DINOv3-H+/16 + LoRA & $R+B(R)$ vs $V+B(V)$ from 7k anchors & 10 & ours & final four-view construction \\
\bottomrule
\end{tabular}
\end{adjustbox}
\end{table}

\Needspace{0.45\textheight}
\section{Same-Pool Correspondence Control}

The detector is optimized with sample-wise cross-entropy and has no pairwise
term. We therefore test whether preserving the explicit one-to-one association
within each training group contributes beyond constructing the two
class-conditional pools. For each seed, a fixed derangement maps every real
anchor to the VAE and blurred-VAE views of another anchor from the same original
7,000-image pool. The exact image multiset, labels, class counts, augmentations,
architecture, and optimization protocol are unchanged; only within-group
correspondence differs.

\begin{table}[H]
\centering
\caption{Same-pool correspondence control. Cells report ACC/AP (\%).
The deranged condition retains the same 7,000-anchor-derived image multiset but
associates each real branch with another anchor's fake branch. Mean and sample
standard deviation are computed across seeds.}
\label{tab:samepool_correspondence}
\setlength{\tabcolsep}{5.5pt}
\renewcommand{\arraystretch}{1.04}
\begin{tabular}{clcccc}
\toprule
Seed & Training grouping & Six ACC & Six AP & Hard4 ACC & Hard4 AP \\
\midrule
42 & OneReal correspondence & 96.32 & 98.48 & 94.79 & 97.50 \\
42 & Same-pool derangement & 95.70 & 98.24 & 93.97 & 97.12 \\
13 & OneReal correspondence & 96.13 & 98.49 & 94.46 & 97.52 \\
13 & Same-pool derangement & 95.56 & 98.19 & 93.76 & 97.05 \\
77 & OneReal correspondence & 96.19 & 98.38 & 94.43 & 97.25 \\
77 & Same-pool derangement & 95.46 & 98.06 & 93.40 & 96.65 \\
\midrule
\multicolumn{2}{l}{OneReal, mean $\pm$ std.} &
$96.21\pm0.10$ & $98.45\pm0.06$ & $94.56\pm0.20$ & $97.42\pm0.15$ \\
\multicolumn{2}{l}{Deranged, mean $\pm$ std.} &
$95.57\pm0.12$ & $98.16\pm0.09$ & $93.71\pm0.29$ & $96.94\pm0.24$ \\
\bottomrule
\end{tabular}
\end{table}

Pool-level content coverage remains matched in this control. The per-seed
ACC/AP values in Table~\ref{tab:samepool_correspondence} complement the mean
paired changes discussed in the main paper.

\section{Expanded View-Design Results}

Table~\ref{tab:supplement_addone} expands the three added-view conditions into
individual benchmark families. The main paper already reports their view
recipes and aggregate Six/Hard4 results; those entries are omitted here.

\begin{table}[H]
\caption{Benchmark-family results for the added-view conditions (ACC/AP, \%).
The main paper reports the corresponding aggregate results. Best ACC and AP
within each displayed benchmark column are bold.}
\label{tab:supplement_addone}
\centering
\small
\setlength{\tabcolsep}{4pt}
\begin{adjustbox}{max width=\textwidth}
\begin{tabular}{lcccccc}
\toprule
Variant & Chameleon & AIGIBench & WildRF & SynthWildX & DRCT-2M & AIGCDetect \\
\midrule
+ real JPEG & \textbf{93.08}/\textbf{95.98} & 93.50/97.22 & 97.00/99.53 & 95.94/98.56 & 98.87/99.99 & 97.32/99.61 \\
+ fake JPEG & 90.48/93.56 & 93.42/96.72 & 98.28/99.70 & 96.22/98.72 & \textbf{99.15}/\textbf{100.00} & 97.34/99.62 \\
+ latent Gaussian & 92.07/95.49 & \textbf{93.83}/\textbf{97.41} & \textbf{98.32}/\textbf{99.72} & \textbf{96.33}/\textbf{98.73} & 99.13/\textbf{100.00} & \textbf{97.59}/\textbf{99.65} \\
\bottomrule
\end{tabular}
\end{adjustbox}
\end{table}

\section{VAE-Family Sensitivity}

Table~\ref{tab:vae_family_sensitivity} reports absolute results for the
reconstruction-family sensitivity study summarized in the main paper.
Each row uses the same seed-42 four-view recipe,
anchor list, blur construction, architecture, and training protocol; only the
VAE family that defines $V$ is replaced.

\begin{table}[H]
\centering
\caption{Single-VAE-family replacement results (seed 42). Cells report
ACC/AP (\%). SD2.1 is the paper-facing default; best ACC and AP per column are bold.}
\label{tab:vae_family_sensitivity}
\setlength{\tabcolsep}{5pt}
\renewcommand{\arraystretch}{1.04}
\begin{tabular}{lcc}
\toprule
VAE family & Six Avg. & Hard4 Avg. \\
\midrule
SD1.4 & 95.92/\textbf{98.59} & 94.78/\textbf{97.81} \\
SD1.5 & 95.97/\textbf{98.59} & \textbf{94.85}/\textbf{97.81} \\
SD2.1 & \textbf{96.32}/98.48 & 94.79/97.50 \\
SD3.5 & 64.20/82.94 & 66.87/73.30 \\
\bottomrule
\end{tabular}
\end{table}

\Needspace{0.65\textheight}
\section{Spectral Intervention Results}

Table~\ref{tab:supplement_spectral} supplies AP, Hard4 ACC, class-specific
accuracies, and pixel distortion for the interventions plotted in the main
paper. The repeated Six ACC series is omitted. RMSE and PSNR compare each
transformed input with its unmodified counterpart on $[0,1]$ pixels; the same
transformed images are evaluated by all three models.

\begin{table}[H]
\caption{Additional frequency-intervention metrics on the complete evaluation
manifest. All performance metrics are percentages; RMSE uses $[0,1]$ pixels
and PSNR uses dB. Single view pair denotes $R/V$.}
\label{tab:supplement_spectral}
\centering
\small
\setlength{\tabcolsep}{4pt}
\begin{adjustbox}{max width=\textwidth}
\begin{tabular}{llrrrrrrr}
\toprule
Model & Intervention & Six AP & Hard4 ACC & Hard4 AP & Six F.Acc & Six R.Acc & RMSE & PSNR \\
\midrule
OneReal & original & 98.48 & 94.79 & 97.50 & 96.62 & 95.43 & 0.0000 & $\infty$ \\
OneReal & remove low & 95.90 & 89.91 & 94.01 & 86.48 & 93.73 & 0.2066 & 13.70 \\
OneReal & remove mid & 77.25 & 68.17 & 68.09 & 55.26 & 79.20 & 0.0943 & 20.51 \\
OneReal & remove high & 85.07 & 75.86 & 76.56 & 77.24 & 79.47 & 0.0527 & 25.56 \\
OneReal & low only & 67.39 & 56.41 & 59.48 & 11.10 & 95.22 & 0.1083 & 19.31 \\
OneReal & mid only & 66.75 & 56.00 & 54.40 & 39.66 & 73.22 & 0.2134 & 13.42 \\
OneReal & high only & 72.08 & 60.65 & 59.96 & 40.80 & 80.94 & 0.2276 & 12.86 \\
\midrule
w/o matched blur & original & 98.31 & 92.02 & 97.21 & 97.79 & 90.03 & 0.0000 & $\infty$ \\
w/o matched blur & remove low & 95.87 & 88.22 & 94.14 & 91.40 & 86.91 & 0.2066 & 13.70 \\
w/o matched blur & remove mid & 77.92 & 67.88 & 68.82 & 57.02 & 78.27 & 0.0943 & 20.51 \\
w/o matched blur & remove high & 86.53 & 75.24 & 79.45 & 67.78 & 86.04 & 0.0527 & 25.56 \\
w/o matched blur & low only & 63.77 & 53.23 & 52.76 & 11.64 & 91.10 & 0.1083 & 19.31 \\
w/o matched blur & mid only & 66.37 & 54.50 & 53.82 & 29.85 & 79.54 & 0.2134 & 13.42 \\
w/o matched blur & high only & 71.62 & 59.05 & 58.47 & 42.54 & 78.80 & 0.2276 & 12.86 \\
\midrule
single view pair & original & 97.75 & 89.64 & 96.46 & 96.46 & 88.04 & 0.0000 & $\infty$ \\
single view pair & remove low & 94.14 & 84.02 & 92.37 & 87.83 & 82.28 & 0.2066 & 13.70 \\
single view pair & remove mid & 78.90 & 68.95 & 72.05 & 60.08 & 75.89 & 0.0943 & 20.51 \\
single view pair & remove high & 87.39 & 76.00 & 81.80 & 68.46 & 84.33 & 0.0527 & 25.56 \\
single view pair & low only & 62.23 & 50.26 & 51.15 & 30.50 & 69.35 & 0.1083 & 19.31 \\
single view pair & mid only & 65.77 & 56.25 & 53.87 & 58.53 & 56.15 & 0.2134 & 13.42 \\
single view pair & high only & 71.24 & 60.71 & 59.79 & 67.08 & 58.77 & 0.2276 & 12.86 \\
\bottomrule
\end{tabular}
\end{adjustbox}
\end{table}

\section{Metric Aggregation and Inference}

Single-class subset rows report side-specific accuracy; their AP is omitted
because a single-class pool does not define a real/fake ranking task. The
family-level aggregation and inference protocol are defined in the main paper.

\Needspace{0.62\textheight}
\section{Detailed Subset Results}

Table~\ref{tab:supplement_synthwildx} reports the SynthWildX class-specific
results not displayed in the main paper. Table~\ref{tab:supplement_generator_counts}
provides sample counts for the main paper's generator-level results without
repeating their ACC/AP values.

\begin{table}[H]
\caption{SynthWildX class-specific results for final OneReal. AP is omitted
for single-class subsets.}
\label{tab:supplement_synthwildx}
\centering
\small
\setlength{\tabcolsep}{3pt}
\begin{adjustbox}{max width=\columnwidth}
\begin{tabular}{llrrrc}
\toprule
Subset & Type & Real & Fake & Total & ACC/AP \\
\midrule
Real & real-only & 431 & 0 & 431 & 92.11/-- \\
DALL-E3 & fake-only & 0 & 445 & 445 & 99.33/-- \\
Firefly & fake-only & 0 & 484 & 484 & 95.45/-- \\
Midjourney v5 & fake-only & 0 & 438 & 438 & 98.86/-- \\
\bottomrule
\end{tabular}
\end{adjustbox}
\end{table}

\begin{table}[H]
\caption{AIGCDetect sample counts for the generator-level results in the main
paper. Every DRCT-2M generator subset has 5,000 fake images and shares the same
5,000-image real pool.}
\label{tab:supplement_generator_counts}
\centering
\small
\setlength{\tabcolsep}{3pt}
\begin{adjustbox}{max width=\columnwidth}
\begin{tabular}{lrrr}
\toprule
Subset & Real & Fake & Total \\
\midrule
ADM & 6,000 & 6,000 & 12,000 \\
DALL-E2 & 1,000 & 1,000 & 2,000 \\
GLIDE & 6,000 & 6,000 & 12,000 \\
Midjourney & 6,000 & 6,000 & 12,000 \\
VQDM & 6,000 & 6,000 & 12,000 \\
BigGAN & 2,000 & 2,000 & 4,000 \\
CycleGAN & 1,321 & 1,321 & 2,642 \\
GauGAN & 5,000 & 5,000 & 10,000 \\
ProGAN & 4,000 & 4,000 & 8,000 \\
SDXL & 2,000 & 2,000 & 4,000 \\
SD1.4 & 6,000 & 6,000 & 12,000 \\
SD1.5 & 8,000 & 8,000 & 16,000 \\
StarGAN & 1,999 & 1,999 & 3,998 \\
StyleGAN & 5,991 & 5,991 & 11,982 \\
StyleGAN2 & 7,988 & 7,988 & 15,976 \\
WhichFaceIsReal & 1,000 & 1,000 & 2,000 \\
Wukong & 6,000 & 6,000 & 12,000 \\
\bottomrule
\end{tabular}
\end{adjustbox}
\end{table}

\end{document}